\documentclass[conference]{IEEEtran}
\IEEEoverridecommandlockouts
\usepackage{cite}
\usepackage{amsmath,amssymb,amsfonts}
\usepackage{algorithmic}
\usepackage{graphicx}
\usepackage{textcomp}
\usepackage{xcolor}
\usepackage{adjustbox}
\usepackage{subfigure}
\usepackage{booktabs} 
\usepackage{multirow}
\usepackage{hyperref}
\usepackage{pifont}
\def\BibTeX{{\rm B\kern-.05em{\sc i\kern-.025em b}\kern-.08em
    T\kern-.1667em\lower.7ex\hbox{E}\kern-.125emX}}
\begin{document}

\title{Dependency-guided Partitioning and Scheduling for Accelerating Vision-Language-Action Inference
}

\author{\IEEEauthorblockN{$^1$Whoi Ree Ha, $^1$Tackgeun You, $^1$Hwasup Lim}
\IEEEauthorblockA{$^1$Korea Institue of Science and Technology}}

\maketitle

 \begin{abstract}
Diffusion-based vision-language-action (VLA) models incur substantial computation and data movement during iterative action generation, challenging real-time robot control.
Identifying reusable computation across these iterations is difficult because reuse boundaries depend on model-specific attention and conditioning mechanisms. 
We introduce VLA-DPS, a dependency-guided partitioning and scheduling framework for accelerating VLA inference without approximating the original computation. 
Starting from annotated inputs, VLA-DPS propagates dependencies through a captured dataflow graph to extract reusable and atomic subgraphs, minimizing redundancy as well as enhancing pipeline flexibility.
Its runtime manages boundary tensors and overlaps subgraph execution while preserving the original intermediate and output values. 
Evaluated on LIBERO and DROID, VLA-DPS achieves average amortized inference speedups of 1.82$\times$, 1.73$\times$, and 1.45$\times$ for GR00T-N1.6, GR00T-N1.7, and $\pi_{0.5}$, respectively.
 \end{abstract}


\section{Introduction}
\label{Intro}

Vision-language-action (VLA) models have emerged as a promising paradigm for general-purpose robot manipulation. 
A pretrained vision-language model (VLM) encodes visual observations and a language instruction, and an action decoder maps the resulting representation to motor commands \cite{brohan2023rt, kim24openvla}. 
Recent architectures employ a flow-matching or diffusion-based action decoder to improve precision over high-dimensional, continuous action spaces \cite{black2024pi_0,bjorck2025gr00t,shukor2025smolvla,li2024cogact}. 
The action decoder generates an entire chunk of continuous actions through an iterative denoising loop.

Despite their effectiveness, diffusion-based VLAs remain costly to execute under the latency constraints of robot control. 
In a conventional synchronous implementation, each prediction requires a VLM inference followed by iterative denoising steps that depend on the action sequence produced by the preceding step. 
The combination of VLM encoding and the repeated diffusion-based decoder incurs substantial computation and data movement \cite{yang2026efficientvla,li2025sp}.
These overheads delay action generation, leading to latency-induced stuttering, oscillations, or task failure in real-time scenarios \cite{fu2024mobile, zhou2026characterizing}.

To reduce inference cost, existing works have explored various methods, including token and layer pruning, feature caching, and selective computation skipping, demonstrating opportunities to accelerate VLA inference. 
VLA-Cache~\cite{xu2026vlacache} reuses visual token representations across successive observations. EfficientVLA~\cite{yang2026efficientvla} combines token and layer pruning with intermediate feature reuse. MoLe-VLA~\cite{zhang2026mole} reduces computation through selective activation of language model layers. 
Reflex~\cite{guo2026reflex} exploits timestep-invariant perception features to support attention caching during streaming inference.
Collectively, these studies demonstrate the benefits of reducing and reusing computation at multiple stages of VLA inference. 

However, distinguishing these reusable computation opportunities itself is a challenging task.
Models such as $\pi_0$~\cite{black2024pi_0}, GR00T~\cite{bjorck2025gr00t}, CogACT~\cite{li2024cogact}, and SmolVLA~\cite{shukor2025smolvla}, differ in parameter size, attention structure, and mechanisms for incorporating observations, robot states, and solver timestep embeddings. 
For example, $\pi_0$ and $\pi_{0.5}$ are two versions of the same VLA model family, with the same core architecture design.
Both adopt in-context conditioning prior to attention layers.
However, $\pi_0$ fuses timestep information directly with noisy action embeddings, whereas $\pi_{0.5}$ uses a separate timestep MLP and adaptive normalization \cite{black2024pi_0,intelligence2025pi05v}. 
Consequently, these models exhibit varying degrees of redundancy at a fine-grained level.
Thus, identifying redundant computations requires tracing dependencies within and across atomic components, motivating a detailed analysis that derives reuse boundaries for different architectures at a refined level.

To address this challenge, we introduce VLA-DPS, a dependency-guided partitioning and scheduling framework to accelerate VLA inference.
Our key observation is that reuse and acceleration opportunities increase at a finer level.
First, by performing an operation-level dependency analysis, we can distinguish eligible reusable intermediate values and computations within the inference scheme across features, modules, and layers.
Furthermore, the fine-grained partitioning provides greater scheduling flexibility that we exploit to enhance the speedup. 
Given a model, we annotate the inputs of diffusion transformers according to their dependency characteristics.
Then, dataflow graph is traced to propagate dependency labels to each operation and tensor.
This information is leveraged to locate the operation boundaries of truly-dynamic region. 
These boundaries serve as reference points for partitioning the dataflow graph into dependent and independent subgraphs in relation to the denoising steps. 
Boundary tensors and reusable subgraphs are managed and scheduled to maximize speedup while maintaining the original intermediate and output results. 
Moreover, the partitioning process produces atomic execution graphs, which increase pipelining efficiency.
At runtime, the original computation is replaced by these scheduled subgraphs, minimizing redundancy and accelerating the VLA inference. 

The main contributions of this paper are as follows:
\vspace{-0.1in}
\begin{itemize}
    \item We introduce an operation-level partitioning method that specializes dependency analysis to the request and solver lifetimes of VLA inference. Starting from input annotations, it automatically extracts reusable subgraphs and their interfaces with the residual dynamic subgraph across module and layer boundaries. The resulting partitioning distinguishes computation reusable within a request, precomputable for a fixed solver schedule, and executable ahead of its consuming denoising step.
    \item The partitioning derives atomic execution paths that improve scheduling and pipeline gains. Each class of non-dynamic subgraphs is established as an independent worker that can be overlapped or computed ahead of time. The fine granularity exposes supplementary scheduling opportunities to accelerate the inference.
    \item We achieve acceleration while preserving the original intermediate and output results. By reconnecting boundary tensors to their original consumers and enforcing data readiness and storage lifetimes, the scheme enables reuse and concurrent execution while retaining the original operations, numerical precision, and timestep updates.
    \item We conduct a comprehensive evaluation of the proposed methodology. It is evaluated on three state-of-the-art diffusion-based VLA models: GR00T-N1.6, GR00T-N1.7 and $\pi_{0.5}$ with two datasets, LIBERO and DROID. Experimental results show that it achieves an average speedup of 1.82$\times$ for GR00T-N1.6, 1.73$\times$ for GR00T-N1.7, and 1.45$\times$ for $\pi_{0.5}$ models.
    
\end{itemize}
\section{Related Work}
\label{sec:RW}

\subsection{Diffusion-based Vision-Language-Action Models}

Vision-language-action (VLA) models integrate visual perception, language understanding, and action prediction to support general-purpose robot manipulation. 
Diffusion or flow-matching action decoders generate continuous action chunks through iterative refinement.
The $\pi_0$~\cite{black2024pi_0} and $\pi_{0.5}$~\cite{intelligence2025pi05v} models integrate VLM representations with flow-matching action experts, while differing in how timestep information conditions action generation. 
CogACT~\cite{li2024cogact} conditions a dedicated diffusion action transformer on VLM-derived representations, whereas GR00T~\cite{bjorck2025gr00t} jointly trains a vision-language module and a diffusion transformer for humanoid control. 
SmolVLA~\cite{shukor2025smolvla} pursues a compact design, combining a small VLM with a flow-matching action expert that alternates cross-attention and self-attention layers.
Although these models share iterative continuous-action generation, their attention structures and conditioning mechanisms induce different computational dependencies.
Our work focuses on identifying and exploiting reusable computation within these action experts through a dependency analysis.

\subsection{Acceleration of Vision-Language-Action Models}
Existing VLA acceleration methods reduce inference cost and control latency through four main mechanisms: caching, pruning, skipping, and asynchronous execution. 
These categories overlap, as individual systems often combine multiple techniques.

\textbf{Caching}
Caching methods reuse intermediate representations across observations or denoising steps. 
VLA-Cache~\cite{xu2026vlacache} reuses key–value representations for minimally changed visual tokens across consecutive observations, while selectively recomputing task-relevant tokens. 
BAC~\cite{ji2026blockwise} introduces block-specific update schedules that account for temporal feature similarity and caching-error propagation. 

\textbf{Pruning} 
Pruning reduces inference cost by removing selected tokens or model layers. EfficientVLA~\cite{yang2026efficientvla} combines task-aware visual-token pruning with language-layer pruning.
VLA-ADP~\cite{pei2026action} incorporates manipulation dynamics into token pruning, combining instruction-based relevance scores with trajectory-based gating.
SpecPrune-VLA~\cite{wang2026specprunevla} adopts action-level and layer-adaptive token pruning, which adjusts pruning aggressiveness according to end-effector motion. 

\textbf{Skipping} 
Skipping selectively bypasses computations during inference. 
MoLe-VLA~\cite{zhang2026mole} uses learned routing to activate a subset of language-model layers according to the input. 
DeeR-VLA~\cite{yue2024deervla} introduces a multi-exit architecture that adapts inference depth to the current situation and resource constraints.
DP-Cache~\cite{zhou2026characterizing} accelerates by skipping redundant intermediate steps in the diffusion process.

\textbf{Asynchronous execution}
Asynchronous methods overlap inference stages or action prediction and execution to reduce control delays. 
Reflex~\cite{guo2026reflex} decouples perception from action generation with context caching.
Real-time Chunking~\cite{black2025realtime} additionally uses inpainting to maintain continuity between successive chunks.
V-AEFusion~\cite{zhou2026characterizing} also decouples VLM from action generation, while updating to newly available observation during denoising steps.

\section{Methodology}
\label{methodology}
\begin{figure*}[ht!]
    \centering
    \includegraphics[width=1.95\columnwidth]{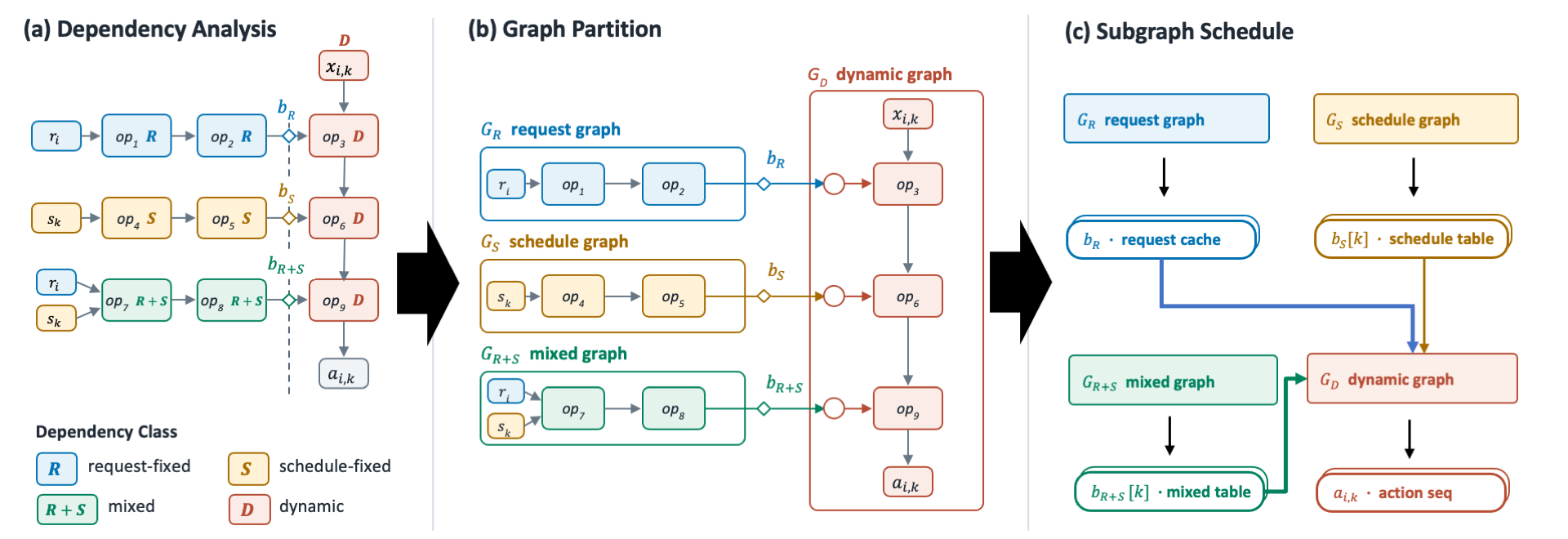}
    \vspace{-0.1in}
    \caption{\textbf{Overview of VLA-DPS.}
(a)~\emph{Dependency Analysis.} The inputs of one denoising step are annotated as
request-fixed ($r_i$, R), schedule-fixed ($s_k$, S), or dynamic
($x_{i,k}$, D), where $i$ indexes requests and $k$ denoising steps.
Each operation $op$ in the captured dataflow graph inherits the dependency class of its input data. Non-dynamic values that feed the dynamic operation become boundary tensors $b_R$, $b_S$, and $b_{R+S}$.
(b)~\emph{Graph Partition}: operations are grouped by class into a request
graph $G_R$, a schedule graph $G_S$, a mixed graph $G_{R+S}$, and the
residual dynamic graph $G_D$. 
(c)~\emph{Subgraph Schedule}: $G_S$ is evaluated once per model for all scheduled
timesteps into a schedule table $b_S[k]$, $G_R$ once per observation into a
request cache $b_R$, and $G_{R+S}$ ahead of each step into a mixed table
$b_{R+S}[k]$. Only $G_D$ executes at every denoising step to produce the
action output $a_{i,k}$, while the original computation unchanged.}
    \label{fig:overview}
    \vspace{-0.1in}
\end{figure*}

In this section, we describe our framework for identifying reusable computation in diffusion-based VLA action decoders and scheduling it to maximize performance.

\subsection{Overview}

\autoref{fig:overview} presents the overall system design for VLA-DPS.
It consists of three stages: operation-level dependency analysis, graph partitioning, and subgraph scheduling. 
Together, these stages separate computations according to their input dependencies and reuse lifetimes while retaining the original decoder operations and solver updates.

In the analysis stage, shown in \autoref{fig:overview}(a), the inputs of a single denoising step are annotated as request-fixed, schedule-fixed, or dynamic, and captured as operation-level dataflow graph.
The annotations are propagated through the graph to distinguish request-fixed (R), schedule-fixed (S), mixed request–schedule (R+S), and dynamic (D) computations. This analysis crosses module and layer boundaries in order to identify reusable and pre-computable intermediate values and redundant computations.

In the partitioning stage, shown in \autoref{fig:overview}(b), intermediate values that directly feed the dynamic computation are selected as boundary tensors, which enables the grouping of operations and values by the predefined dependency classes. 
Each group is extracted as subgraphs to replace the original computational graph with its boundaries. 
The resulting graph modules, referenced weights, and boundary manifest are saved as executable artifacts.

In the scheduling stage, shown in \autoref{fig:overview}(c), the redundant computation is removed by evaluating schedule-fixed subgraph once at initialization, request-fixed subgraph once per observation.
Moreover, the mixed subgraph can be computed in advance rather than dynamically to further accelerate the inference.
The outputs of these subgraphs supply the dynamic graph at the corresponding denoising step.
Furthermore, the fine-grained nature of our subgraphs allows us to exploit pipelining advantages to a great degree.
Each subgraph is only responsible for the execution paths of a single denoising step.
Separating these stages permits overlapping of multiple subgraphs and VLM execution, improving the data readiness and maximizing available execution resources, as further illustrated in \autoref{fig:schedule}.

\subsection{Dependency Analysis and Partitioning}

VLA-DPS builds on established principles of dependency analysis, code motion, and partial evaluation. 
A captured decoder step exposes dependencies among tensor inputs, but does not itself specify their availability and reuse across invocations.
We make these execution contracts explicit through input annotations.
These contracts guide the extraction of reusable producer graphs and their interfaces with the residual decoder. 
The runtime then manages the resulting values according to their request and timestep lifetimes, enabling reuse and advance execution across decoder invocations.

We represent one decoder invocation using three groups of inputs: request context ($r_i$), the scheduled timestep ($s_k$), and the current noisy action sequence ($x_{i,k}$), where $i$ indexes requests/observations and $k$ indexes denoising timesteps.
The request context includes the VLM representation and any robot state, masks, or embodiment information held fixed throughout timesteps. 
We export a tensor-only wrapper around one denoising step, including the request preprocessing relevant to the action expert.

\subsubsection{Input Annotation and Propagation}
Each input is labeled as R, S, or D to indicate request context, schedule inputs, and the evolving action sequence, respectively. 
Each operation inherits the union of its input dependency sets.

Propagation follows the captured graph in a topological order. 
An operation with any D dependency remains dynamic, including operations that also depend on R or S. 
This conservative rule identifies reuse supported by the captured dataflow without relying on intermediate values being numerically similar across steps. 
It yields four execution classes as explained in the following.

\textbf{Request-fixed (R)}
Operations with request-fixed dependency set depend on the observation-specific context but are independent of both the evolving action sequence and the solver timestep. 
Their outputs ($b_R$) can be computed once for request $i$ and reused throughout its denoising trajectory. 
Examples include projections of fixed vision–language features and robot-state preprocessing when their inputs remain unchanged within the request.

\textbf{Schedule-fixed (S)}
Operations with schedule-fixed dependency set depend only on a known solver input, such as a timestep or noise level. 
Their outputs vary across denoising steps, but the output for each scheduled timestep is fixed for a given model and execution configuration. 
We therefore evaluate the schedule producer for all $K$ timesteps during initialization and retain a table ($b_S[k]$) for subsequent requests. 
This reuse requires unchanged weights, solver schedule, and relevant execution configuration.

\textbf{Mixed (R+S)}
Operations with mixed dependency set combine request-specific information with schedule-dependent values while remaining independent of $x_{i,k}$. 
They require a distinct evaluation for each request–timestep pair, but all their inputs are available once the request context is ready. 
Consequently, their outputs $b_{R+S}[k]$ can be precomputed before the corresponding dynamic steps. 
This separation exposes scheduling opportunities as described in Section~\ref{sec:schedule}.

\textbf{Dynamic (D)}
Operations with dynamic dependency set depend on the evolving noisy action sequence or its descendants. 
These operations remain in the residual expert and execute at each denoising step because their required inputs become available through the iterative loop. 
They are ineligible for the dependency-based hoisting.

\subsubsection{Boundary Selection}
After propagation, we restrict attention to nodes on a path to the model output, excluding unused branches and export checks that do not contribute to that output.
Then each live node is classified as R, S, or R+S that directly supplies a dynamic operation. 
The partition traces operation dependencies rather than layer boundaries, allowing a projection or conditioning branch to be extracted while its action-dependent consumers remain in the expert.

For example, consider an AdaLN branch in \autoref{eq:adaln1} to~\autoref{eq:adaln4} with timestep embedding ($s_k$) and action-dependent hidden state ($h_{i,k}$):
%
\begin{align}
    h'_{i,k} &= (\operatorname{LN}(h_{i,k}) \odot \gamma_k) + \beta_k \label{eq:adaln1} \\ 
    \gamma_k &= 1 + \operatorname{broadcast}(\mathrm{scale}) \label{eq:adaln2} \\ \beta_k &= \operatorname{broadcast}(\mathrm{shift}) \label{eq:adaln3}\\
    \mathrm{scale, shift} &= \operatorname{Split}(\operatorname{Linear}(\operatorname{SiLU}(s_k)))
    \label{eq:adaln4}
\end{align}
Although the module output changes at every denoising step, the conditioning branch depends only on the scheduled timestep. 
Dependency propagation therefore places the projection, split, broadcast views, and scale offset in the schedule producer (\autoref{eq:adaln2},~\autoref{eq:adaln3},~\autoref{eq:adaln4}). 
The resulting scale and shift tensors ($\gamma_k$, $\beta_k$) form boundaries with the dynamic multiplication and addition. 
Their values can be retained across requests, while layer normalization (LN) and modulation remain in the residual expert (\autoref{eq:adaln1}).

\begin{figure*}[ht!]
    \centering
    \includegraphics[width=1.9\columnwidth]{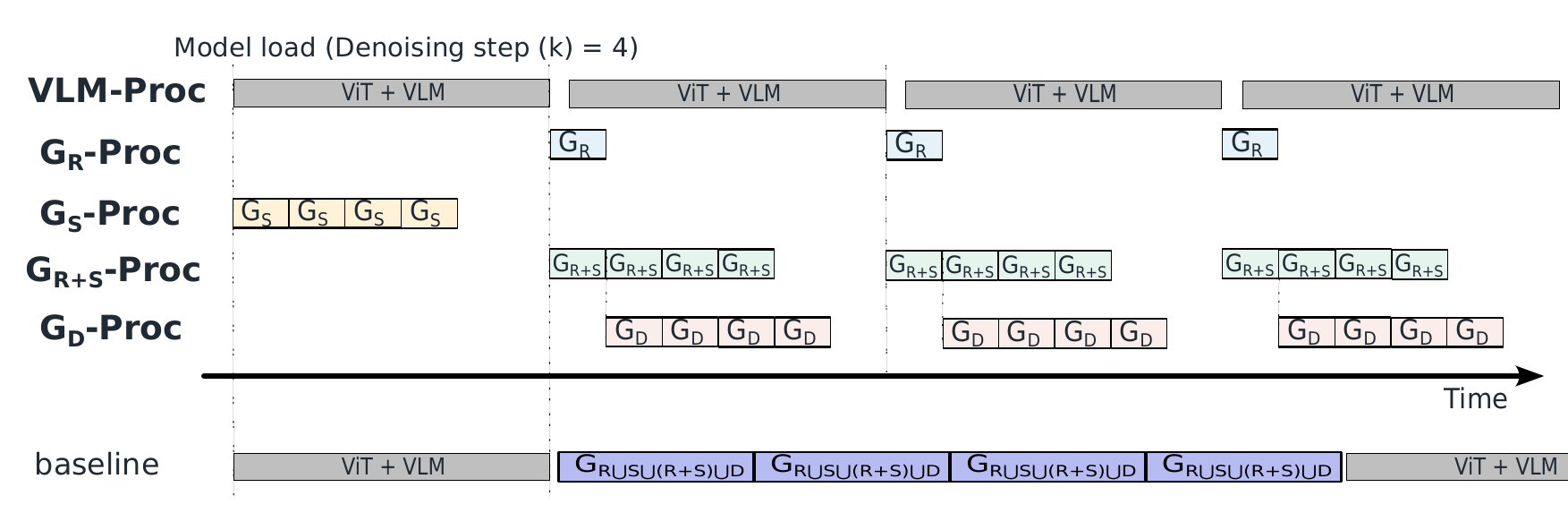}
    \vspace{-0.1in}
    \caption{\textbf{Subgraph pipelining and scheduling in VLA-DPS}
(idealized timeline, $K{=}4$ denoising steps, and block widths are
illustrative). Each row is a separate worker process. At model load, the
$G_S$ worker evaluates the schedule graph once for all $K$ timesteps and
retains the results for subsequent requests. For each observation, once
the VLM process produces the request context (dotted lines), $G_R$ runs
once and $G_{R+S}$ computes its per-step outputs ahead of the dynamic
expert, so step $k$ of $G_D$ overlaps with step $k{+}1$ of $G_{R+S}$, and
the dynamic trajectory of observation $i$ overlaps with VLM encoding of
observation $i{+}1$. The baseline (bottom) runs the VLM followed by $K$
serial invocations of the full, unpartitioned decoder step.}
    \label{fig:schedule}
\end{figure*}

\subsection{Subgraph Scheduling}
\label{sec:schedule}

\autoref{fig:schedule} illustrates detailed scheduling of VLA inference for the proposed framework under ideal conditions.
The partitioning process exposes independently schedulable work at both the subgraph and timestep levels. 
Each subgraph is assigned to a separate process.


\subsubsection{Preserving Exactness}
VLA-DPS preserves the original computation by relocating operations while retaining their operators, parameters, arithmetic dependencies, and numerical precision. 
At each partition boundary, the original intermediate value is replaced by an explicit consumer input.
The boundary manifest records its identity and argument order, ensuring that the dynamic graph receives the corresponding tensor for the correct request and timestep.
Reusable values are computed using the extracted original operations while their defining inputs remain unchanged. 
Boundary storage retains tensor values and data types, with layout-preserving copies used when independent ownership is required. 
At runtime, schedule-dependent outputs are retained as separate per-step tensors to preserve their original layouts. 
Producer completion is synchronized before consumption, and exported storage remains valid until the consumer finishes, preventing incomplete reads or premature reuse during pipelined execution. 
The dynamic graph retains the original solver recurrence and update order. 
Under identical observations, weights, initial noise, solver schedules, and precision, each extracted operation therefore produces the same intermediate value as the original execution.

\subsubsection{Pipelined Asynchronous Execution}
\label{subsec:pipe}

\autoref{fig:schedule} illustrates the scheduling opportunities exposed by separating reusable computation from the action-dependent path. 
Each subgraph can execute once its own inputs are available. 
In particular, $G_R$ and $G_{R+S}$ can become ready after the request context is produced, while $G_S$ is independent of the observation. 
Ancestor operations, from R, are deliberately included in the mixed graph.
As a result, its execution does not require the outputs of the separately exported request and schedule producers.  
This ensures that the non-dynamic subgraphs have no execution dependency on one another for better parallelism.

At the denoising step level, mixed graph evaluations for different timesteps do not depend on the evolving action sequence or on one another. 
After the boundary values for step $k$ become available, $G_D$ at that step could execute concurrently with the mixed producer for a later step, $k+1$. 
Supporting this schedule requires publishing mixed results separately and establishing completion dependencies for their consumers. 
Thus, finer partitioning exposes work that can run ahead of the timestep while retaining the necessary ordering of action-dependent computation.

Across requests, the VLM and producers for context $i+1$ can overlap the dynamic trajectory for context $i$ after the first context has been prepared. 
Each trajectory continues to use boundary tensors associated with its own observation and timestep indices. 
This pipeline allows request preparation to proceed while the expert is occupied with previously prepared context, reducing idle intervals when hardware resources are available.

However, we denote that extensive pipelining across subgraphs and timesteps, exploiting all available parallelism does not necessarily minimize inference latency. 
Concurrent workers compete for shared GPU resources, including execution units, memory bandwidth, and cache capacity. 
In particular, overlapping additional subgraph computations with the VLM can delay observation embedding generation for the next iteration, offsetting the benefit of the overlap. 
Finer execution granularity also introduces synchronization and inter-process communication overhead, which can outweigh the gains from overlapping small subgraphs.
Differences in the computational characteristics of the VLM and action expert, as denoted in \cite{zhou2026characterizing, jiang2026fast}, can nevertheless make selected overlaps beneficial when their resource demands are complementary. 
The resulting benefit depends on the model architecture, input shapes, and target hardware. 
Our partitioning therefore exposes scheduling flexibility.
The subgraphs can execute concurrently when overlap shortens the inference critical path, or sequentially when resource contention and coordination overhead make concurrency less effective.
\section{Implementation}

\textbf{Dataset} 
LIBERO \cite{liu2023libero} is a simulated benchmark for language-conditioned manipulation and knowledge transfer. 
We use observations and instructions from the selected LIBERO tasks as inference workloads, with each model’s benchmark-specific input and action configuration.
DROID \cite{b0f0fc3db6994936988c2a106774a47c} is a large-scale dataset of real-world robot manipulation.
It includes camera observations, robot state, language instructions, and demonstrated actions collected in diverse environments.
Together, LIBERO and DROID exercise the framework on inputs from controlled simulation and diverse physical scenes.

\begin{table}[t]
    \centering
    \caption{\textbf{Evaluated model configurations.} For each fine-tuned
checkpoint: number of denoising steps per action chunk ($K$), action
dimension, action horizon, number of diffusion
transformer layers, and action-expert parameter count.}
    \label{tbl:models}
    \vspace{0.1in}
    \begin{adjustbox}{max width=\columnwidth}
    \begin{tabular}{cccccc}
\toprule
    & Denoising    & Action  & Action & Diffusion & Diffusion \\ 
    & step  & dimension    & horizon & layers  & Parameters\\ \midrule
GR00T-N1.6-LIBERO    & 4 & 29 & 16  & 32 & 1.4B\\
GR00T-N1.6-DROID     & 8 & 29 & 16  & 32 & 1.4B \\ \midrule
GR00T-N1.7-LIBERO    & 4 & 132 & 40 & 32 & 1.6B \\
GR00T-N1.7-DROID     & 4 & 132 & 40 & 32 & 1.6B \\ \midrule
$\pi_{0.5}$-LIBERO  & 10 & 32 & 10 & 18 & 300M\\
$\pi_{0.5}$-DROID   & 10 & 32 & 15 & 18 & 300M\\
\bottomrule
\end{tabular}
    \end{adjustbox}
    \vspace{-0.2in}
\end{table}


\begin{table}
    \caption{\textbf{Compared baselines and their acceleration mechanisms.}
All methods use the same checkpoints as the baseline. Method-specific
settings follow the original publications.}
    \centering
    \vspace{0.1in}
    \small
    \begin{adjustbox}{max width=0.9\columnwidth}
    \label{tb:comp}
    \begin{tabular}{cc}
\toprule
    Name & Acceleration methods\\
    \midrule
    baseline & PyTorch eager  \\ \midrule    
    baseline-graph & export captured graph  \\ \midrule
    VLA-Cache & visual feature caching \\
   \midrule
    VLA-ADP & token pruning \\ \midrule
    SP-VLA & token pruning + dynamic model skipping \\ \midrule
    VLA.cpp & C++ runtime with prefix caching \\ \midrule
    V-AEFusion & asynchronous inference scheme \\ 
    \bottomrule

\end{tabular}    
    \end{adjustbox}
    \vspace{-0.1in}
\end{table}

\textbf{Base Models}
We evaluate our framework on GR00T-N1.6, GR00T-N1.7, and $\pi_{0.5}$. 
All three models generate continuous action chunks through iterative flow matching, while differing in their vision–language backbones, attention interfaces, and conditioning mechanisms.

GR00T-N1.6 combines an Eagle vision–language backbone with a flow-matching action transformer. 
It utilizes alternating self-attention and cross-attention diffusion transformers.
GR00T-N1.7 replaces the Eagle with Cosmos-Reason2 model, based on Qwen3-VL.
The action expert also varies in preprocessing path for combining robot state, action sequence, and timestep embeddings.

 $\pi_{0.5}$ combines a PaliGemma backbone with a 300M-parameter flow-matching action expert. 
 The expert attends to the observation prefix and noisy action tokens through a masked attention interface. 
 We retain this existing cache in our baseline, allowing evaluation of additional reusable computation beyond the model’s native prefix reuse.
 
For each base model, we use the corresponding fine-tuned variants according to datasets, with their associated observation processing, normalization statistics, and embodiment configuration, further detailed in \autoref{tbl:models}.
Although GR00T-N1.7 states that the diffusion layers have been decreased to 16, the finetuned models still employ 32 diffusion layers.
Comparison is conducted using the same checkpoint and our optimization requires no additional model training.

\textbf{Baselines} As shown in \autoref{tb:comp}, we reproduce five VLA acceleration methods (VLA-Cache~\cite{xu2026vlacache}, VLA-ADP~\cite{pei2026action}, SP-VLA~\cite{li2025sp}, VLA.cpp~\cite{nguyen2026vlacpp}, and V-AEFusion~\cite{zhou2026characterizing}) based on their publications and released code. 
As reported in their paper, we reproduce VLA-Cache with a similarity threshold of 0.996 and reuse token ratio ($\tau_{task}$) of 0.5. 
For VLA-ADP we evaluate with the retention ratio of 0.7, and with SP-VLA, we set the deliberation ratio to 0.5.
These methods are selected not only for their relevance to our framework but also for  representing the variety of popular acceleration techniques, namely caching, pruning, skipping, using C++ runtime optimization, and asynchronous inference.
The baseline results are based on PyTorch eager implementation without additional optimizations and baseline-graph executes the exported, unpartitioned action expert graph used in the baseline execution.

\begin{table*}[ht!]
    \centering
    \caption{\textbf{Amortized inference latency (ms).} VLM: vision-language
backbone; AE: action expert over all denoising steps; Inference:
steady-state interval between consecutive action chunks. For sequential
methods, inference equals the per-chunk latency. For asynchronous
methods (V-AEFusion and Ours), the VLM and AE overlap, so Inference is
shorter than their sum. Speedup is relative to the PyTorch eager
baseline of the same configuration.}
    \vskip 0.1in
    \label{tbl:main}
    \begin{adjustbox}{max width=1.8\columnwidth}
    \begin{tabular}{cccccccccc}
    \toprule
    \centering
     &   & \multicolumn{4}{c}{LIBERO}  & \multicolumn{4}{c}{DROID} \\
    \cmidrule(lr){3-6} \cmidrule(lr){7-10}
    Base Model & Methods &   VLM & AE & Inference & Speedup & VLM & AE & Inference & Speedup \\
    \midrule
\multirow{8}{*}{GR00T-N1.6} & baseline & 16.99 & 27.09 & 44.19 & - & 16.11 & 51.86 & 68.95 & - \\ \cmidrule{2-10}
    & baseline-graph & 17.29 & 25.56 & 43.08 & 1.03$\times$ & 16.41 & 47.53 & 65.12 & 1.06$\times$ \\ \cmidrule{2-10}
    & VLA-Cache & 16.16 & 25.04 & 41.64 & 1.06$\times$ & 13.72 & 49.60 & 64.03 & 1.08$\times$ \\ \cmidrule{2-10}
    & VLA-ADP & 14.00 & 23.15 & 37.21 & 1.19$\times$ & 14.25 & 45.89 & 61.01 & 1.13$\times$\\ \cmidrule{2-10}
    & SP-VLA & \textbf{13.00} & 20.71 & 33.79 & 1.31$\times$ & \textbf{12.93} & 38.52 & 52.23 & 1.32$\times$ \\ \cmidrule{2-10}
    & VLA.cpp & 13.67 & \textbf{18.51} & 32.49 & 1.36$\times$ & 16.85 & \textbf{37.27} & 54.90 & 1.26$\times$ \\ \cmidrule{2-10}
    & V-AEFusion & 21.59 & 28.94 & 28.97 & 1.53$\times$ & 22.13 & 51.66 & 51.72 & 1.33$\times$ \\ \cmidrule{2-10}
    & \textbf{VLA-DPS (Ours)} & 20.80 & 23.60 & \textbf{23.80} & \textbf{1.86$\times$} & 21.29 & 38.54 & \textbf{38.58} & \textbf{1.79$\times$}\\
    \midrule
    \multirow{8}{*}{GR00T-N1.7} & baseline & 17.59 & 27.33 & 44.93 & - & 20.91 & 27.03 & 48.92 & - \\ \cmidrule{2-10}
    & baseline-graph & 17.97 & 24.97 & 43.24 & 1.04$\times$ & 21.24 & 24.43 & 46.89 & 1.04$\times$ \\ \cmidrule{2-10}
    & VLA-Cache & 16.20 & 25.80 & 42.24 & 1.06$\times$ & 19.27 & 25.61 & 45.33 & 1.08$\times$ \\ \cmidrule{2-10}
    & VLA-ADP & 16.05 & 25.17 & 41.42 & 1.08$\times$ & 18.34 & 24.85 & 43.95 & 1.11$\times$\\ \cmidrule{2-10}
    & SP-VLA & \textbf{13.90} & 22.60 & 36.67 & 1.23$\times$ & \textbf{14.77} & \textbf{19.20} & 34.63 & 1.41$\times$ \\ \cmidrule{2-10}
    & VLA.cpp & 19.10 & \textbf{19.63} & 40.49 & 1.11$\times$ & 19.37 & 19.64 & 41.06 & 1.19$\times$ \\ \cmidrule{2-10}
    & V-AEFusion & 24.97 & 27.51 & 27.76 & 1.62$\times$ & 25.80 & 30.67 & 30.72 & 1.59$\times$ \\ \cmidrule{2-10}
    & \textbf{VLA-DPS (Ours)} & 23.16 & 21.79 & \textbf{25.77} & \textbf{1.74$\times$} & 24.94 & 25.16 & \textbf{28.36} & \textbf{1.73$\times$}\\
    \midrule
    \multirow{8}{*}{$\pi_{0.5}$} & baseline & 45.24 & 57.22 & 102.78 & - & 45.11 & 57.35 & 103.07 & - \\ \cmidrule{2-10}
    & baseline-graph & 45.27 & 64.99 & 110.54 & 0.93$\times$ & 46.45 & 64.94 & 111.55 & 0.92$\times$ \\ \cmidrule{2-10}
    & VLA-Cache & 45.45 & 49.58 & 95.36 & 1.08$\times$ & 41.79 & 52.39 & 95.68 & 1.08$\times$ \\ \cmidrule{2-10}
    & VLA-ADP & \textbf{36.32} & 45.88 & 83.60 & 1.23$\times$ & \textbf{34.48} & 50.26 & 85.72 & 1.20$\times$\\ \cmidrule{2-10}
    & SP-VLA & 36.94 & 42.76 & 80.34 & 1.28$\times$ & 35.63& \textbf{43.84} & 79.50 & 1.30$\times$ \\ \cmidrule{2-10}
    & VLA.cpp & 36.81 & \textbf{42.56} & 79.85 & 1.29$\times$ & 36.32 & 44.39 & 81.24 & 1.27$\times$ \\ \cmidrule{2-10}    
    & V-AEFusion & 55.02 & 83.10 & 83.14 & 1.24$\times$ & 53.75 & 82.46 & 82.50 & 1.25$\times$ \\ \cmidrule{2-10}
    & \textbf{VLA-DPS (Ours)} & 51.28 & 71.43 & \textbf{71.46} & \textbf{1.44$\times$} & 49.11 & 70.58 & \textbf{70.61} & \textbf{1.46$\times$}\\
    \bottomrule
    
\end{tabular}        
    \end{adjustbox}    
\end{table*}

\textbf{Setup}
We implement graph capture and partitioning using PyTorch’s export and FX interfaces.
Experiments run on a single NVIDIA GeForce RTX 4090 GPU, using batch-size-one inference, averaging over 100 observations. 
GR00T-N1.7 uses PyTorch 2.9.0, while GR00T-N1.6 and $\pi_{0.5}$ use PyTorch 2.7.1. 
CUDA 12.8 is utilized for all models. 
CUDA multi-process service (MPS) enables concurrent GPU execution across subgraph processes.
CUDA inter-process communication (IPC) allows for zero-copy of intermediate data between different subgraphs.
\section{Evaluation}

In this section, we conduct a comprehensive analysis of our proposed framework.
We compare and analyze results compared to state-of-the-art works on VLA acceleration.

\subsection{Latency Evaluation}

\autoref{tbl:main} reports the amortized latency evaluation of VLA-DPS against other baselines.
It measures the steady-state interval between consecutive chunks.
A shorter interval enables more frequent policy updates, reducing stalls for replacement chunks.
VLM refers to the vision-language model, while AE stands for action expert with diffusion-based transformers.

Our framework achieves the lowest amortized inference latency in all six model–benchmark configurations, providing 1.44–1.86$\times$ speedup over the original baseline and a geometric-mean speedup of 1.66$\times$. 
As expected, the speedup gain is relatively moderate for $\pi_{0.5}$ models, averaging 1.45$\times$, while GR00T-N1.7 achieves 1.73$\times$ and GR00T-N1.6 achieves 1.82$\times$.
This is due to the prefix reuse already implemented in $\pi_{0.5}$ models.

Compared to baseline-graph, which exports the unpartitioned one-step action expert to replace the naive PyTorch eager execution, VLA-DPS achieves 1.75$\times$, 1.67$\times$, and 1.56$\times$ speedup over GR00T-N1.6, GR00T-N1.7 and $\pi_{0.5}$ models, respectively.
One interesting finding is that exporting the captured graph incurs additional overhead for $\pi_{0.5}$ models. 
This is due to the hand-written AE loop of $\pi_{0.5}$ that minimizes the module calls per step.
Hence, PyTorch eager execution suffers less from the Python overhead, while graph interface overhead from exporting the captured graph results in an increased latency.

\textbf{VLA-Cache}
VLA-Cache~\cite{xu2026vlacache} reuses visual-token representations based on similarity between successive observations. 
Given that the GR00T family adopts very limited number of image tokens ($\approx$150), and $\pi_{0.5}$ natively supports prefix caching of visual tokens, the speedup gain is minute.
On the other hand, our methodology identifies reusable intermediate values and computations regardless of the feature space.
As a result, on average, our inference latency is 1.56$\times$ faster compared to VLA-Cache.

\textbf{VLA-ADP}
VLA-ADP~\cite{pei2026action} reduces visual-token computation through action-aware pruning. Its overall speedup is greater on $\pi_{0.5}$ with 1.22$\times$, on average, than on the GR00T models with 1.13$\times$, on average.
It is consistent with the longer visual sequences processed by $\pi_{0.5}$ ($>$ 500).
Longer visual sequences provide a larger target for reducing token-dependent computation, although the resulting benefit also depends on pruning settings and execution overhead.

However, it still shows room for improvement in locating redundancy in AE computation.
In particular, for GR00T models, our framework achieves comparable or lower AE latency, even with the resource contention from overlapping kernels.
This also substantiates the variety of architecture usage in VLA models, requiring fine-grained analysis.

\textbf{SP-VLA}
SP-VLA~\cite{li2025sp} combines visual-token pruning with action-aware model scheduling, reducing both spatial redundancy and the frequency of expensive model invocations. It achieves $1.23$--$1.41\times$ overall speedup across the evaluated configurations. Its effectiveness is particularly evident on GR00T-N1.7-DROID, where VLM and AE durations decrease by 29.4\% and 29.0\%, respectively, relative to the baseline.

However, shorter component durations do not necessarily produce the shortest completion interval. On GR00T-N1.6-DROID, SP-VLA and our method have nearly identical AE durations. 
Despite its longer VLM duration, our framework reduces amortized inference time from 52.23 to 38.58 ms, a 26.1\% reduction. 
Similarly, on GR00T-N1.7-DROID, SP-VLA executes both components faster individually, but we achieve a 1.22$\times$ speedup over SP-VLA. 
The results, therefore, highlight complementary optimization opportunities native within the VLA models.

\begin{table}[t]
    \centering
    \small
    \caption{Computation and memory breakdown of GR00T-N1.6 action expert.
Percentages are relative to naive execution.}
    \vskip 0.1in
    \begin{adjustbox}{max width=0.8\columnwidth}
    \label{tbl:g1.6}

\begin{tabular}{ccccc}
    \toprule
    & \multicolumn{2}{c}{Operations} & \multicolumn{2}{c}{Memory Usage} \\ \cmidrule(lr){2-3} \cmidrule(lr){4-5}
    &  GFLOPs & vs naive (\%) & MiB & vs naive (\%) \\ \midrule
R &  42.3 & 8.2 & 813 & 30.0 \\ 
S &  1.3 & 0.2 & 302 & 11.1 \\
D ($\cup$R+S) &  348.1 & 67.1 & 1591 & 58.8 \\ \midrule
Total &  391.7 & 75.5 & 2706 & 100 \\ \bottomrule
\end{tabular}
    \end{adjustbox}
    \vspace{-0.2in}
\end{table}

\textbf{VLA.cpp}
VLA.cpp~\cite{nguyen2026vlacpp} combines observation-dependent feature and projection reuse with a native C++ execution backend, persistent computation graphs, and reusable buffers. 
These mechanisms address dispatch and allocation overhead in addition to repeated conditioning computation.

For GR00T-N1.6, our partitioning process alone accelerates AE from 27.09 to 16.61 ms, and from 51.86 to 31.59 ms (shown in \autoref{tbl:abl}), compared to 18.51 and 37.27 ms of VLA.cpp for LIBERO and DROID settings, respectively.
This translates to an additional reduction of 13\%, indicating that the use of dataflow analysis assists in locating greater redundancy.
Also, even with faster individual components, the overall speedup is limited.
Compared to VLA.cpp, VLA-DPS reduces GR00T-N1.7's inference interval by 1.51$\times$ on average.
Combined, these results highlight the importance of execution scheduling alongside fine-grained analysis that enables greater redundancy identification.

\begin{figure}[t]
    \centering
   \includegraphics[width=\columnwidth]{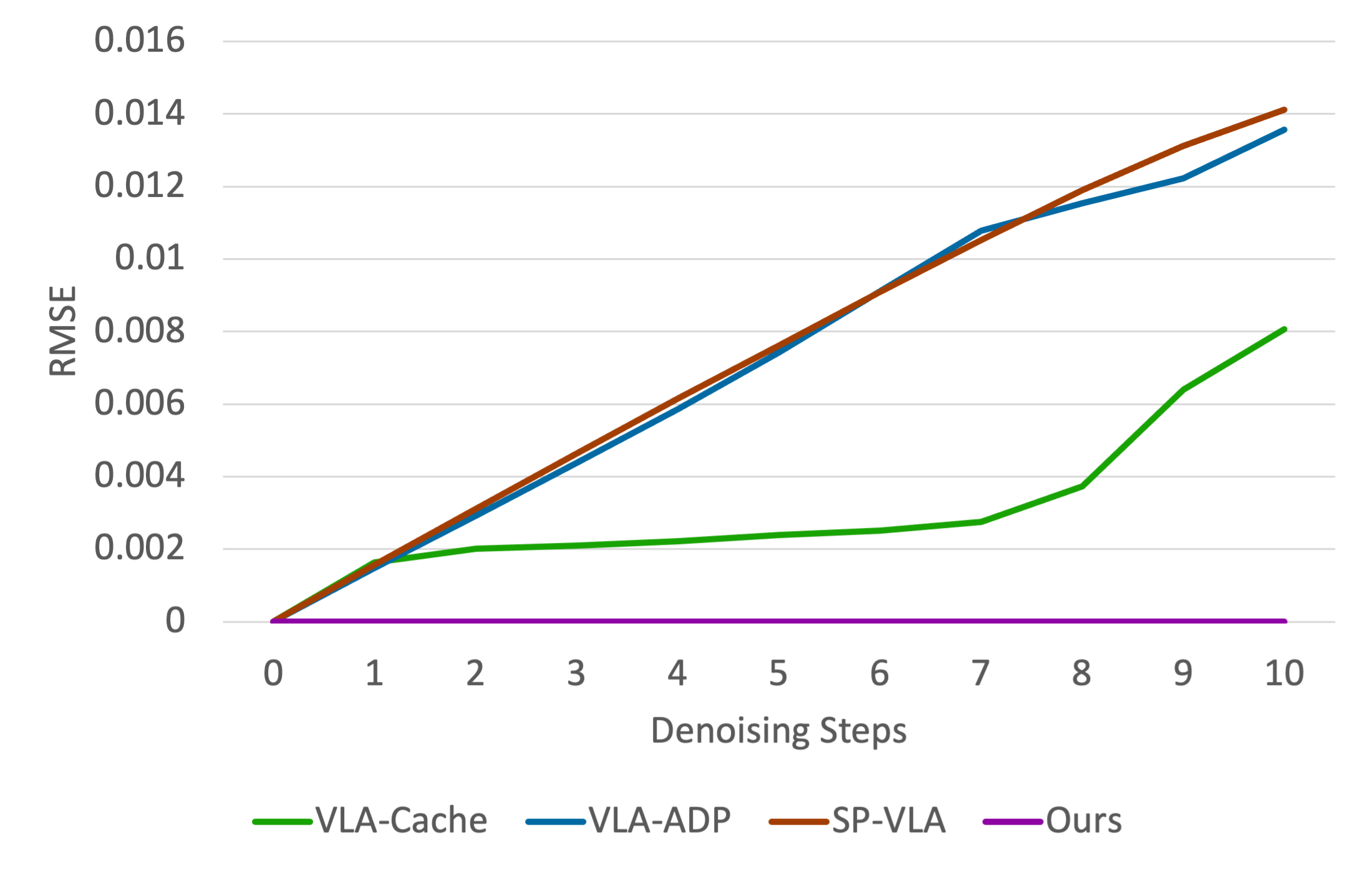}
    \vspace{-0.2in}
    \caption{RMSE per denoising step for $\pi_{0.5}$-LIBERO. SP-VLA error is recorded when it does not skip the model.}    
    \label{fig:rmse}
    \vspace{-0.2in}
\end{figure}

\textbf{V-AEFusion}
V-AEFusion~\cite{zhou2026characterizing} demonstrates that overlapping execution can provide substantial improvements without uniformly accelerating individual components. 
On GR00T-N1.7-LIBERO, it yields $1.62\times$ speedup, while AE duration remains nearly unchanged at 27.51 ms. 
Its concurrent VLM and AE durations are also similar, allowing substantial overlap. 
On GR00T-N1.6-DROID, however, the AE duration is more than twice the VLM duration, leaving a longer expert stage exposed and limiting the speedup to $1.33\times$.

The $\pi_{0.5}$ results reveal a further limitation. 
The stage balance alone is insufficient when concurrent execution causes severe resource contention.
On LIBERO, VLM duration increases from 45.24 to 55.02 ms and AE duration from 57.22 to 83.10 ms. 
The corresponding inference interval is 83.14 ms, yielding only $1.24\times$ speedup. DROID exhibits a similar pattern. 
These increases are consistent with stronger contention under the more expensive frontend/VLM workload in $\pi_{0.5}$.

Our framework combines overlap with increasing the pipeline flexibility of the iterative expert. 
Relative to V-AEFusion, it reduces $\pi_{0.5}$'s AE duration from 83.10 to 71.43 ms on LIBERO and from 82.46 to 70.58 ms on DROID, with approximately 14\% reductions in the corresponding completion intervals. 
These results show that fine-grained partitioning and pipelining can reduce the critical path for asynchronous schemes.

\begin{table*}[t]
    \centering
    \caption{Ablation Study on GR00T-N1.6 (ms). Partition removes redundant computation identified by the dependency analysis. The pipeline implements overlapping subgraphs for acceleration. }
    \vskip 0.1in
    \label{tbl:abl}
    \begin{adjustbox}{max width=1.9\columnwidth}
        \begin{tabular}{cccccccccccc}
\toprule
   &  &  \multicolumn{5}{c}{LIBERO} & \multicolumn{5}{c}{DROID} \\
   &  &  \multicolumn{5}{c}{(denoising step = 4)} & \multicolumn{5}{c}{(denoising step = 8)} \\ \cmidrule(lr){3-7} \cmidrule(lr){8-12}
   & Async  & VLM & AE & Inference & AE speedup & Total Speedup & VLM & AE & Inference & AE speedup & Total Speedup \\ \midrule
baseline & \ding{53} & 16.99 & 27.09 & 44.19 & - & - & 16.11 & 51.86 & 68.95 & - & - \\ 
\multicolumn{1}{l}{+prefix cache} & \ding{53} & 16.84 & 22.90 & 40.15 & 1.18$\times$ & 1.10$\times$ & 16.10 & 46.28 & 62.79 & 1.12$\times$ & 1.10$\times$ \\
\multicolumn{1}{l}{+partition} & \ding{53}& 16.35 & 16.61 & 34.27 & 1.63$\times$& 1.29$\times$ & 16.19 & 31.59 & 48.85 & 1.64$\times$ & 1.41$\times$ \\
\midrule
baseline-async & \ding{51} & 21.59 & 28.79 & 28.90 & 0.94$\times$ & 1.53$\times$ & 20.55 & 51.08 & 51.46 & 1.02$\times$ & 1.34$\times$ \\
\multicolumn{1}{l}{+partition} & \ding{51} & 21.35 & 26.92 & 27.12 & 1.01$\times$ & 1.63$\times$ & 20.69 & 45.42 & 45.46 & 1.14$\times$ & 1.52$\times$ \\
\multicolumn{1}{l}{+pipeline} & \ding{51} & 20.80 & 23.60 & 23.80 & 1.15$\times$ & 1.86$\times$ & 21.29 & 38.54 & 38.58 & 1.35$\times$ & 1.79$\times$ \\
\bottomrule
\end{tabular}
    \end{adjustbox}
    \vspace{-0.1in}
\end{table*}

\subsection{Operations and Memory Breakdown}

\autoref{tbl:g1.6} breaks down the computation and memory footprint of the partitioned GR00T-N1.6 action expert. 
The memory size includes parameters and intermediate tensors used for computation.
In this setting, the dynamic graph (D) encompasses the mixed graph (R+S), as its small size (memory usage of 1.2 MiB) provided insufficient benefit to offset the additional execution overhead.

VLA-DPS reduces the total computation to 391.7 GFLOPs, eliminating 24.5\% of the original operations through dependency-guided reuse. 
The request-fixed region requires 42.3 GFLOPs and is evaluated once per observation, while schedule-fixed computation requires 1.3 GFLOPs and can be precomputed for the configured solver schedule. 
The dynamic region retains 348.1 GFLOPs, accounting for 88.9\% of the partitioned computation. 
These results show that the transformation removes repeated evaluations of reusable operations while retaining the action-dependent computation required by the original solver. 
By extracting reusable regions across operation boundaries, VLA-DPS concentrates the iterative expert on computations that depend on the evolving action estimate.

Although the memory usage is equivalent to the baseline as we do not prune any layers or tokens, VLA-DPS substantially reduces the memory footprint of the repeatedly executed dynamic graph. 
This is particularly beneficial for the heavily memory-bound action expert, whose performance is constrained by repeated parameter accesses during iterative denoising \cite{jiang2026fast,zhou2026characterizing}.
The request-fixed and schedule-fixed regions account for 1,115 MiB, or 41.2\% of the original memory footprint, leaving 1,591 MiB associated with the dynamic graph. 
By computing these reusable regions separately and caching their outputs, VLA-DPS reduces the required memory accessed by each dynamic invocation, potentially lowering repeated tensor traffic and alleviating memory-bandwidth pressure. 
Consequently, the benefit of partitioning extends beyond the reduction in GFLOPs.
Isolating memory-intensive reusable computation can accelerate the iterative expert while preserving the original model parameters and total memory storage.

\subsection{Error Evaluation}


\autoref{fig:rmse} illustrates the average RMSE for each denoising step for the $\pi_{0.5}$-LIBERO model.
Note that SP-VLA error values are recorded for when it does not skip the model, as model skipping bypasses the denoising steps.
The difference in the feature values of the generated action sequence relative to the baseline result was utilized to calculate the RMSE.
As shown, VLA-Cache, VLA-ADP, and SP-VLA methods introduce deviations compared to the baseline results.
These studies exploit similarities and normalization results to locate sufficiently reusable features.
Then, reuse/prune/skip occurs to minimize computation and memory traffic.
However, as a result, these methods do not preserve the exact context or follow the execution paths, inducing divergence from the original output.

Although these methods report high success rates on their evaluated tasks despite introducing approximation errors, these results do not guarantee that the impact of approximation remains small across other tasks and deployment settings.
As no analytical correctness criterion is established that ensures lossless results, the validation cannot be generalized.
Moreover, small per-step deviations may accumulate along closed-loop trajectories, potentially affecting subsequent observations and decisions.
In our evaluation, VLA-DPS maintains zero RMSE relative to the baseline throughout the ten-step denoising trajectory. 
This result supports the numerical fidelity of our execution scheme, which retains the original operations and supplies each dynamic invocation with the boundary tensors corresponding to the correct request and timestep.
Also, we report that across all six configurations and 100 requests per configuration, the intermediate noisy action sequences and the final action sequence have been evaluated to have a maximum absolute difference of 0 compared to the baseline.

\subsection{Ablation Study}

\autoref{tbl:abl} presents a cumulative ablation of VLA-DPS on GR00T-N1.6, progressively incorporating prefix caching, dependency-guided partitioning, and scheduling. 
LIBERO and DROID use four and eight denoising steps, respectively. 
All speedups are measured against the original baseline. 

Prefix caching provides a simple mechanism for reusing fixed context across denoising steps. 
It is one of the most popular techniques, but yields limited improvements. 
It reduces AE duration from 27.09 to 22.90 ms on LIBERO and from 51.86 to 46.28 ms on DROID, corresponding to $1.18\times$ and $1.12\times$ speedup. 
The resulting overall improvements are only $1.10\times$. 
Adding dependency-guided partitioning further reduces AE duration by an additional 27.5\% and 31.7\% relative to prefix caching. 
These results establish additional performance benefits beyond the implemented context cache.
The automatically extracted regions include conditioning computations outside visual-prefix projections and embodiment-specific projections.

Scheduling and pipelining further improve overall performance despite increasing individual component durations. 
Relative to partitioned sequential execution, AE duration increases by 42.1\% on LIBERO and 22.0\% on DROID, while VLM duration also increases. 
These increases are consistent with contention for shared GPU execution and memory resources during overlapping kernel execution. 
Nevertheless, pipelining reduces amortized inference time from 34.27 to 23.80 ms on LIBERO and from 48.85 to 38.58 ms on DROID, providing additional reductions of 30.6\% and 21.0\%. 

Moreover, compared to the coarse-grained asynchronous baseline, scheduling and pipelining introduce an additional 1.21$\times$ and 1.33$\times$ speedup for LIBERO and DROID, respectively.
Compared to async-partitioning, which only removes redundancy without pipelining, the full framework diminishes AE latency by an additional 12.3\% and 15.1\% for LIBERO and DROID, respectively.
The fine-grained partitioning of subgraphs minimizes the critical path by relocating the subgraphs.
Consequently, the complete framework achieves $1.86\times$ and $1.79\times$ overall speedup. 

The two workloads also illustrate how the execution profile affects each optimization.
For DROID, with twice as many denoising steps, AE accounts for a larger fraction of baseline inference time, taking 3.2$\times$ longer than VLM.
Thus, the removal of redundant computation is more evident in partitioning, achieving $1.41\times$ versus $1.29\times$ for LIBERO.
Before overlap, LIBERO's partitioned VLM and AE durations are nearly equal, whereas DROID's AE takes approximately twice as long as its VLM, leaving a longer expert stage exposed after overlap. 
Thus, additional denoising steps can increase the opportunity for reuse while changing the relative benefit of pipelining.
Because the datasets and input configurations also differ, these observations indicate trends rather than isolating the effect of denoising-step count.

\subsection{Discussion}

We acknowledge that our current scheme can potentially increase observation-to-action latency compared to the baseline, as hardware resource contention from the pipelined execution of VLM and AE elongates each component's latency.
However, as suggested in~\cite{zhou2026characterizing}, we can apply prefix updates in the midst of denoising steps to relax the end-to-end latency increase.
Analysis on this staleness can be interesting, but we believe that this subject is beyond the scope of this paper, which centers around exact acceleration via dependency analysis.

Furthermore, task success rate is also not studied in this paper.
Real-world deployment has not been evaluated, which includes overheads related to cameras and robot manipulation.
This is an interesting subject for future work as model latency can affect observations, which can affect the task success rate even if the numerical fidelity of the model is preserved.

Lastly, as implied in the paper, different target hardware and models can affect the effectiveness of our approach. 
Expanding our framework to CogACT~\cite{li2024cogact}, which utilizes a larger VLM, PatchWAM~\cite{wang2026action}, which incorporates VLA with World model, and edge devices are fascinating future directions.

\section{Conclusion}

This paper presents VLA-DPS, a dependency-guided partitioning and scheduling framework that identifies and removes redundant computation automatically without approximation. 
An operation-level dependency analysis over the traced dataflow graph classifies every operation by its relation to the denoising loop and locates the boundaries of the truly-dynamic region. 
The graph is partitioned at these boundaries, where the boundary tensors between subgraphs are reconnected to their original consumers at runtime. 
Because the analysis follows data dependencies rather than module or layer boundaries, it exposes reuse that per-model manual implementations overlook.
Furthermore, because it never relies on numerical similarity across steps, the optimized execution preserves the original operations, numerical precision, and solver updates. 
The same partitioning yields atomic execution graphs that give the scheduler the freedom to overlap multiple subgraphs and vision-language backbone. It shows up to 1.86$\times$ speedup on state-of-the-art VLA models.


\bibliographystyle{unsrt}
\bibliography{bibliography}


\end{document}